\documentclass[letterpaper, 10 pt, conference]{ieeeconf}  

\IEEEoverridecommandlockouts                              

\usepackage{graphics} 
\usepackage{epsfig} 
\usepackage{mathptmx} 
\usepackage{times} 
\usepackage{amsmath} 
\usepackage{amssymb}  
\usepackage{xcolor}
\usepackage{siunitx}
\usepackage{booktabs}
\usepackage{multirow}
\renewcommand{\baselinestretch}{0.95}
\usepackage[font=footnotesize, labelfont=bf]{caption}

\title{\LARGE \bf
Offline to Online: Real time Speed and Traversability adaptation for Global Costmaps
}

\author{Kasi Viswanath$^{1}$, Jason M. Gregory$^{2}$, and Srikanth Saripalli$^{1}$
\thanks{*This research was developed with funding from the Defense Advanced Research Projects Agency (DARPA) and DEVCOM Army Research Laboratory (ARL) and was accomplished under Cooperative Agreement Number W911NF-21-2-0064. The views, opinions and/or findings expressed are those of the authors and should not be interpreted as representing the official views or policies of DARPA, ARL or the U.S. Government.}
\thanks{$^{1}$J. Mike Walker '66 Department of Mechanical Engineering, Texas A\&M University, College Station, TX 77840, USA
        {\tt\small kasiv, ssaripalli@tamu.edu}}%
\thanks{$^{2}$DEVCOM Army Research laboratory, Adelphi, MD, USA
        {\tt\small  jason.m.gregory1.civ@army.mil}}%
}

\begin{document}

\maketitle
\thispagestyle{empty}
\pagestyle{empty}

\begin{abstract}
Global traversability maps built from overhead data can extend a ground vehicle's planning horizon far beyond its onboard sensors. In practice, such maps are fit once offline and deployed unchanged, so their accuracy can decay with temporal changes in the environment. The vehicle, meanwhile, continuously observes its own speed, providing a direct measure of the terrain's traversability from the vehicle's perspective. We introduce an online probabilistic model that uses these sparse onboard measurements to correct a stale global map. A Gaussian process (GP) learns the residual between observed and predicted speed over learned appearance and geometry embeddings, so corrections propagate to terrain of similar composition while regions the vehicle has not observed retain the offline estimate. GP uncertainty is used to gate replanning when a map change is sufficiently supported. We present results in simulation and in field testing aboard a Clearpath Warthog over large distances at two outdoor sites, including recovery from a route rendered impassable by seasonal growth. Across the field trials, the adapted maps yield higher effective velocity, smoother traversal, and fewer operator interventions than the offline prior.

\end{abstract}

\section{Introduction \& Related Work}

Long-horizon off-road navigation requires terrain information beyond the range of onboard sensors. Global traversability maps built from satellite imagery, aerial LiDAR, and vector maps provide this information over large areas~\cite{silver2008high,viswanath2026learningtraversabilitylonghorizon}. However, these maps are typically constructed offline and remain fixed during deployment. Terrain conditions can change with season and weather, and the response of a particular vehicle to a surface may differ from what the offline model predicts. As a result, the global map can become inconsistent with the terrain actually encountered by the vehicle.

Vehicle observations provide a direct source of information for correcting this mismatch. Several works have learned traversability from vehicle motion, using traction~\cite{gasparino2022wayfast,cai2024evora} or achievable speed~\cite{cai2022risk}. In particular, Cai et al.~\cite{cai2022risk} showed that speed can capture terrain variation that is not represented by fixed semantic classes. These observations, however, are sparse and concentrated along the vehicle's trajectory, while the global map covers a much larger area. A useful adaptation method must therefore propagate information from observed terrain to unvisited regions without discarding the offline prior where no evidence is available.

Prior work addresses subsets of this problem. Offline methods construct global traversability priors from overhead information~\cite{silver2008high,viswanath2026learningtraversabilitylonghorizon,sivaprakasam2026distillingglobaltraversabilitypriors}, but these priors are fixed once deployed. Online methods learn from vehicle experience~\cite{castro2023how,frey2023fast,sivaprakasam2025salon}, but generally focus on the terrain within onboard sensing range. Other approaches extend vehicle observations to larger regions using spatial models. Sofman et al.~\cite{sofman2006improving} used overhead features to generalize costs learned from onboard observations, while some have adapted energy and slip models from vehicle experience~\cite{wei2020energy,quann2020offroad,cunningham2017locally}. These works suggest that Gaussian processes provide a natural way to combine sparse observations with a prior while representing uncertainty, but they do not directly address online correction of a global, overhead-derived traversability map for long-horizon planning.

We address this problem by treating the offline map as a prior rather than a fixed estimate. We convert the offline traversability map into a speed prior and use a Gaussian process (GP)~\cite{10.7551/mitpress/3206.001.0001} to learn the residual between this prior and the speed observed by the vehicle. The GP is conditioned on a terrain representation that combines pretrained satellite-appearance and aerial-LiDAR geometry features. Thus, corrections are propagated according to terrain similarity rather than spatial proximity, while regions without supporting observations retain the offline estimate. The posterior uncertainty further provides a measure of confidence in the correction, which we use to determine when the global planner should replan.

The main contributions of this paper are as follows:
\begin{enumerate}
\item An online residual GP that adapts an overhead-derived speed prior using vehicle speed observations while retaining the prior in regions without supporting evidence.
\item A fused terrain representation from pretrained appearance and geometry encoders that enables spatial propagation of corrections based on terrain similarity.
\item An uncertainty-aware replanning mechanism that updates the global route only when the predicted speed change is sufficiently significant and reliable.
\end{enumerate}

We evaluate the complete adaptation and replanning framework in simulation and field experiments with a Clearpath Warthog at two sites, including a case where seasonal vegetation growth makes an initially traversable route impassable.

\section{Preliminaries}

\subsection{Gaussian Process}
\label{sec:gp_prelim}

Consider the problem of estimating an unknown function 
$f$ from a noisy set of observations, in a setting where both the estimate and the trust placed in it are required. Parametric regression suffices for the estimate, committing to a functional form, fitting its parameters and returning a point prediction. A Gaussian process (GP) provides both, by treating the values of $f$ at all possible inputs as one large collection of random variables of which any finite subset is jointly Gaussian.

GP formalizes this by characterizing:
\begin{equation}
    f(\mathbf{x}) \sim \mathcal{GP}\big(m(\mathbf{x}),\,k(\mathbf{x},\mathbf{x}')\big),
    \label{eq:gp_def}
\end{equation}
specified by a mean function $m(\mathbf{x})$, the expectation of $f$ prior to
observing data, and a covariance kernel $k(\mathbf{x},\mathbf{x}')$, which
states how strongly the function values at two inputs constrain one another and
thereby determines the class of functions the GP favours. Given $N$ noisy
observations
\begin{equation}
    y_i = f(\mathbf{x}_i) + \epsilon_i, \qquad \epsilon_i \sim \mathcal{N}(0,\sigma_n^2),
\end{equation}
the outputs and the function value at a query point $\mathbf{x}_*$ are jointly
Gaussian by construction, and conditioning yields a closed-form posterior
\begin{align}
    \mu(\mathbf{x}_*) &= m(\mathbf{x}_*) + \mathbf{k}_*^\top(K+\sigma_n^2I)^{-1}\big(\mathbf{y}-m(X)\big), \label{eq:gp_mean}\\
    \sigma^2(\mathbf{x}_*) &= k(\mathbf{x}_*,\mathbf{x}_*) - \mathbf{k}_*^\top(K+\sigma_n^2I)^{-1}\mathbf{k}_*, \label{eq:gp_var}
\end{align}
where $K \in \mathbb{R}^{N\times N}$ is the kernel matrix over the observed
inputs, $\mathbf{k}_*$ the vector of covariances between $\mathbf{x}_*$ and
those inputs, and $m(X)$ the prior mean evaluated at them.
\begin{figure*}[ht]
    \centering
    \includegraphics[width=0.95\textwidth]{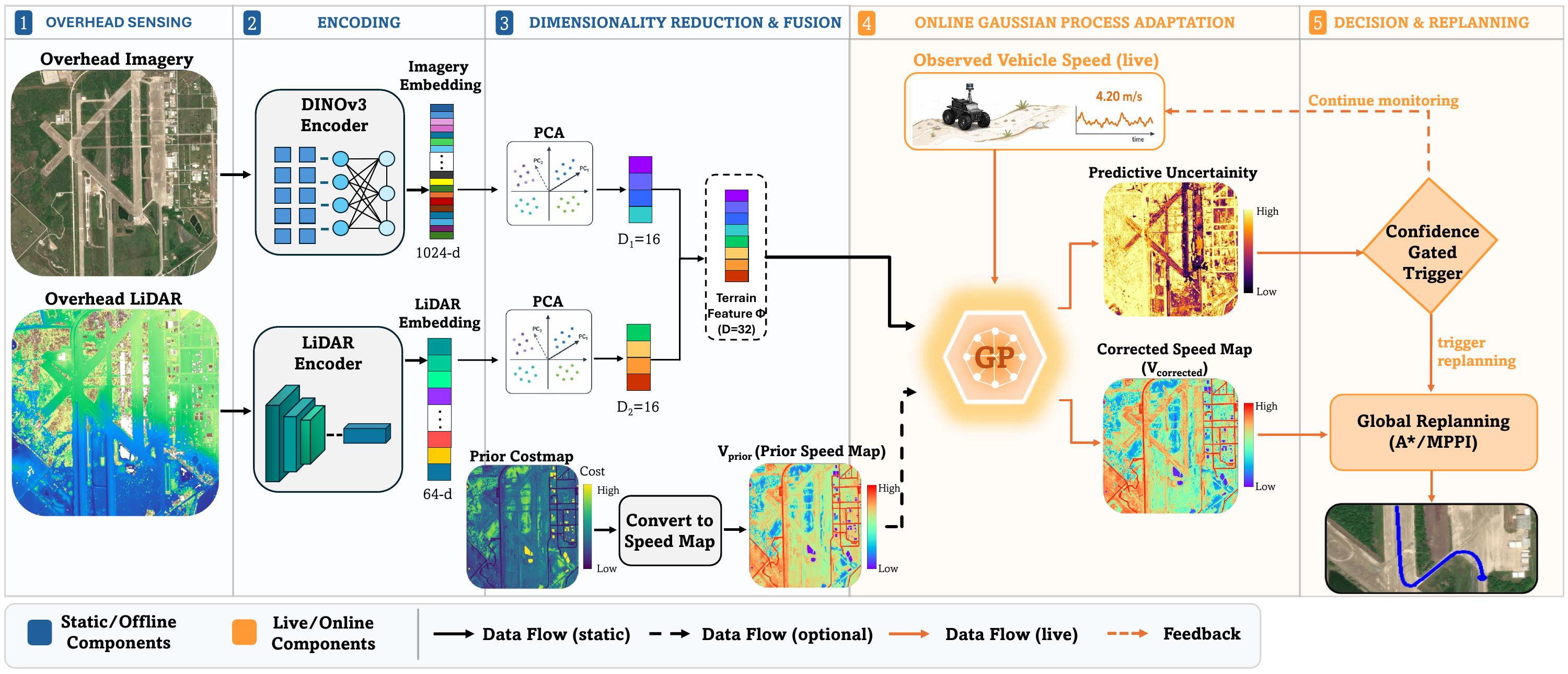}
    \caption{System overview. Overhead imagery and aerial LiDAR are encoded by DINOv3 and a pre-trained LiDAR encoder, reduced by per-modality PCA to $D_1=D_2=16$, and concatenated into the terrain feature $\boldsymbol{\phi}$. A GP maps $\boldsymbol{\phi}$ to residual speed, fit online from speed observed during the traverse. An offline speed prior, where available, enters as the GP mean function (dashed), so the prediction reduces to the prior where no evidence has accumulated. The GP emits a corrected speed map and a predictive uncertainty, which gate replanning. \textcolor{blue}{Blue} denotes offline components and \textcolor{orange}{orange} online ones.}
\label{fig:architecture}
\vspace{-0.4 cm}
\end{figure*}

\subsection{Embeddings}\label{sec:embeddings}
Overhead sources provide complementary views of the terrain. Satellite imagery captures appearance cues such as vegetation cover and water bodies, while aerial LiDAR and derived digital elevation models capture geometric properties such as elevation gradients and canopy structure. We encode each modality with a pre-trained model to obtain dense, spatially registered feature maps that
represent these complementary terrain characteristics.

DINOv3~\cite{simeoni2025dinov3} ViT-L/16 pre-trained on SAT-493M, is a self-supervised vision transformer model trained on a corpus of 493 million satellite and aerial images at \SI{0.6}{\meter} ground sample distance. The model outputs a 1024-dimensional token per $16{\times}16$ patch, computed with global attention, so semantically related regions yield correlated embeddings even when spatially distant. Pre-training on overhead imagery closes the domain gap to natural-image foundation models, and the features transfer to canopy height estimation, land-cover segmentation and object detection without fine-tuning. These embeddings are treated as a semantic feature map.

For geometry we use the LiDAR encoder of ~\cite{viswanath2026learningtraversabilitylonghorizon}, a 2M-parameter convolutional neural network trained self-supervised for costmap prediction on rasterized height, slope and intensity from aerial point clouds. The model is trained on a large corpus of overhead LiDAR scans with varying terrain. The output is a 64-dimensional feature map capturing the geometric overlay of the terrain. The point clouds used for the training were drawn from the USGS 3DEP program~\cite{usgs_lidar_2024} repository.

\section{Gaussian Process for Speed Prediction and Adaptation}
Speed is a rich feedback signal from the vehicle: it is a direct, continuous consequence of vehicle--terrain interaction, physically meaningful in units the planner already reasons about, and observable in real time. Given a terrain representation grounded in the semantics and geometry of a region, we can learn a relationship between the terrain representation and the speed a vehicle can sustain. We therefore introduce an adaptation module that predicts terrain-dependent vehicle speed and refines a prior speed map as observations accumulate. Gaussian Process Regression (GPR) is used to model this relationship, providing posterior predictions at unobserved locations by exploiting similarity in their terrain representations.

\subsection{Terrain Representation}
\label{sec:terrain_rep}
The GPR input must be a feature representing the terrain. The scalar costmap value is a natural candidate, being readily available and directly relevant to planning. However, the cost is an indirect, many-to-one representation of the underlying terrain, influenced not only by its physical properties but also by algorithmic design choices and vehicle-specific considerations. A given cost may, therefore, arise from different combinations of appearance and geometry, making it difficult to determine which terrain properties produced the assignment. Since velocity corrections should generalize by physical similarity rather than incidental cost similarity, we instead use the per-modality embeddings from Sec.~\ref{sec:embeddings}, DINOv3 for appearance and LiDAR geometry features directly as the GPR input.

Each cell $c$ of a map with resolution $m\times n$ is therefore associated with
\begin{equation}
    \boldsymbol{\phi}_c = \big[\boldsymbol{\phi}^{\text{img}}_c,\;
    \boldsymbol{\phi}^{\text{lidar}}_c\big] \in \mathbb{R}^{D},
    \label{eq:phi}
\end{equation}
The concatenation of the embeddings is bilinearly interpolated to the map grid from the coarser resolution at which the encoders operate.

Used in raw form, however, this representation is a poor GPR input for two reasons. First there is a dimensional imbalance between DINO and LiDAR features. The 1024-dimensional DINOv3 embedding is an order of magnitude larger than the 64-dimensional LiDAR embedding, causing the combined representation to be disproportionately influenced by visual appearance while underrepresenting the geometric information captured by LiDAR. Second, its combined dimensionality is high relative to the limited observations available within a single online mission, so pairwise distances concentrate and the kernel loses discriminative power, compounding the $O(N^3)$ cost of standard GPR inference.

We address both issues with Principal Component Analysis (PCA)~\cite{Jolliffe2002Principal}, applied independently to each modality and fit offline, retaining $D_1$ and $D_2$ components ($D=D_1+D_2$) rather than reducing the concatenation directly, which would preserve the same imbalance in the retained subspace. Over this representation we use a Rational Quadratic kernel (RQ),
\begin{equation}
   k(\boldsymbol{\phi},\boldsymbol{\phi}') = \sigma_f^2
\Big(1 + \frac{1}{2\alpha}\sum_{d=1}^{D}
\frac{(\phi_d-\phi'_d)^2}{\ell_d^2}\Big)^{-\alpha}
    \label{eq:rq}
\end{equation}
with multi-lengthscales $\ell_d$ across $D$ dimensions. The rational quadratic is a scale mixture of squared-exponential kernels, with the shape parameter $\alpha$ controlling the spread of that mixture. We learn $\alpha$ jointly with the remaining hyperparameters by marginal likelihood maximization, so the model infers how many scales the terrain requires rather than committing to one. This suits terrain, where broad regions of uniform class coexist with local roughness within a class. 

Alternatives include the single-scale Radial Basis Function (RBF) and the finite-smoothness Mat\'ern kernel. At the observation counts available within a single mission ($N \approx 10^2$--$10^3$) none improves held-out prediction, and we adopt $D_1 = D_2 = 16$ ($D=32$) with Eq.~(\ref{eq:rq}). Sec.~\ref{sec:ablation} reports the comparison.

\subsection{Speed Prediction via Gaussian Process Regression}
\label{sec:gp_updater}

\subsubsection{Problem Setup}
\label{sec:gp_setup}

Consider a vehicle navigating from a start cell $c_1$ to a goal cell $c_G$ over the map $\mathcal{C}$. Given an achievable speed field $V$, the travel time of a route $\tau$ is
\begin{equation}
J(\tau) = \sum_{c \in \tau} \frac{\Delta(c)}{V(c)},
\label{eq:objective}
\end{equation}
where $\Delta(c)$ denotes the distance traversed within cell $c$. The optimal route therefore depends on the achievable speed field, which is not known a priori.

An offline estimate of this field is obtained from a continuous costmap
$C_{\text{map}} \in (0,1]^{|\mathcal{C}|}$ as
\begin{equation}
V_{\text{prior}}(c) =
\left(1-C_{\text{map}}(c)\right)V_{\max}.
\label{eq:vprior}
\end{equation}
Although $V_{\text{prior}}$ is available over the entire map, it may not
accurately reflect the terrain encountered at deployment. In contrast, speed
observations $V_{\text{obs}}(c)$ are obtained sequentially only along the
traversed cells $\mathcal{O}_t \subset \mathcal{C}$.

Because these observations are sparse and route-biased, spatial interpolation alone cannot reliably update the unvisited portions of the map. We therefore use the terrain representation $\boldsymbol{\phi}_c \in \mathbb{R}^D$ from Sec.~\ref{sec:terrain_rep}, which is available for every cell, to generalize observed speed discrepancies to visually and geometrically similar terrain.

\begin{figure*}[t]
\centering
\includegraphics[width=0.95\textwidth, height = 6 cm]{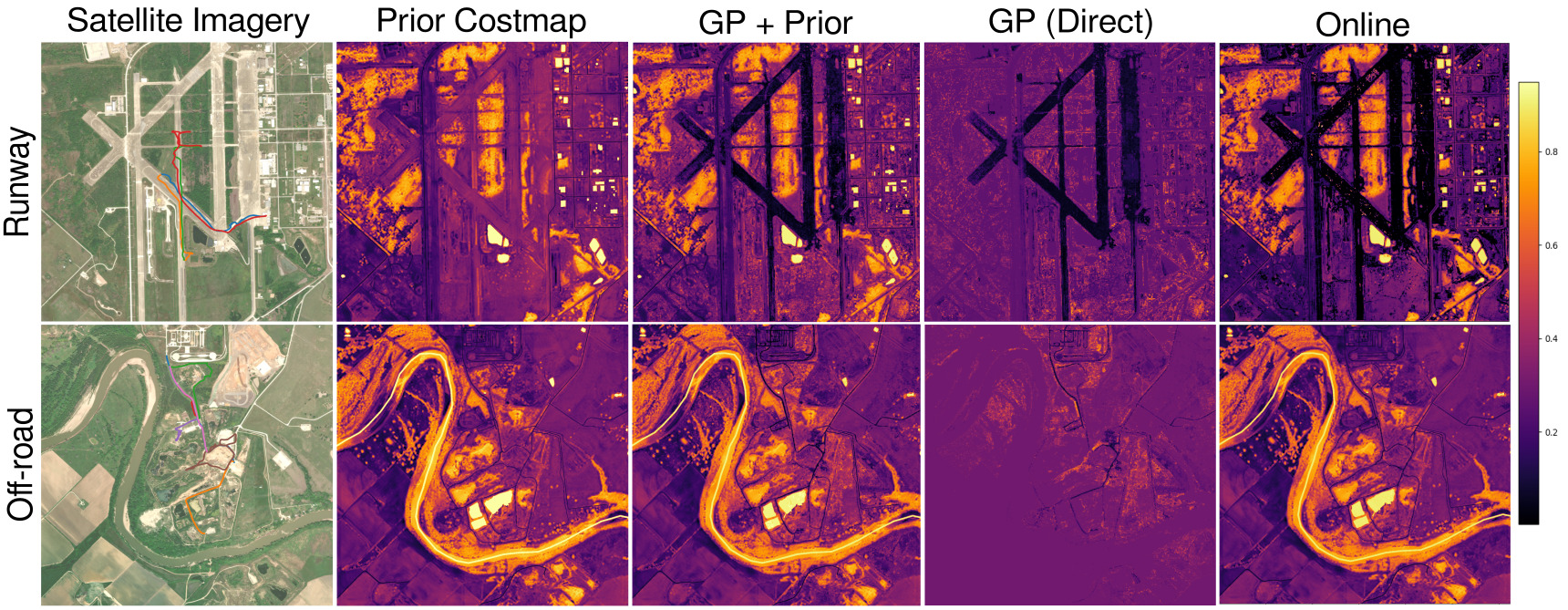}
\caption{Costmaps at both sites after the field traversals. Columns show the satellite imagery with the training traverses overlaid, the offline prior, and the maps produced by GP\,+\,prior, GP (direct) and Online. GP\,+\,prior sharpens the prior along the runway and the off-road trail while retaining the prior's estimate away from the observed feature support. GP (direct) recovers the same corridors but predicts nominal speed wherever no evidence has accumulated, which is most of the off-road map. color denotes normalized cost.}
\label{fig:gp_costmaps}
\vspace{-0.4 cm}
\end{figure*}

\subsubsection{Speed Correction Model}
\label{sec:gp_model}

Rather than learning the achievable speed directly, we model the discrepancy
between the observed speed and the offline estimate. For each observed cell,
we define
\begin{equation}
V_{\text{obs}}(c)
=
V_{\text{prior}}(c)
+
\zeta(\boldsymbol{\phi}_c)
+
\epsilon_c,
\qquad c \in \mathcal{O}_t,
\label{eq:gp_observation}
\end{equation}
where $\zeta(\boldsymbol{\phi}_c)$ is the terrain-dependent correction and
$\epsilon_c \sim \mathcal{N}(0,\sigma_n^2)$ accounts for measurement noise
and short-timescale variation in vehicle dynamics. Equivalently, the observed
residual is
\begin{equation}
\zeta_c
=
V_{\text{obs}}(c)-V_{\text{prior}}(c).
\label{eq:zeta}
\end{equation}

We model the residual field as a zero-mean Gaussian process,
\begin{equation}
\zeta(\boldsymbol{\phi})
\sim
\mathcal{GP}\left(
0,
k(\boldsymbol{\phi},\boldsymbol{\phi}')
\right),
\label{eq:gp_residual}
\end{equation}
where the kernel from Eq.~(\ref{eq:rq}) defines similarity between terrain
representations. Given observations collected up to time $t$, the GP posterior
provides a residual mean $\mu_\zeta(\boldsymbol{\phi}_{c_*})$ and variance
$\sigma_\zeta^2(\boldsymbol{\phi}_{c_*})$ for any cell $c_*$, including
unvisited cells. The corrected speed estimate is then
\begin{equation}
\hat{V}(c_*)
=
V_{\text{prior}}(c_*)
+
\mu_\zeta(\boldsymbol{\phi}_{c_*}).
\label{eq:vhat}
\end{equation}
Where no offline map is available, $V_{\text{prior}}$ is replaced throughout by
a constant nominal speed $\bar{v}$; the model is unchanged, and only the
estimate it reverts to on unsupported terrain differs. We refer to this variant
as GP (direct).

Modeling the residual rather than the absolute speed preserves the offline map
where observations provide little support. As $\boldsymbol{\phi}_{c_*}$ becomes
dissimilar to the observed terrain, $\mu_\zeta(\boldsymbol{\phi}_{c_*})$
approaches zero and the predicted speed reverts to $V_{\text{prior}}(c_*)$,
while the posterior variance approaches the GPR prior variance. Thus, the model
propagates corrections to similar terrain without assigning unconstrained speed estimates to unsupported regions.




\subsection{Decision and Replanning}
\label{sec:replan}

Replanning is expensive and disruptive, so $\hat V$ is not handed to the global planner on every online update. Instead, a gate compares the current map against the one the active plan was computed from, and fires only when the difference is both large enough to matter and better explained by terrain change than by model uncertainty.


Let $\hat V_t$ and $\tilde\sigma_t$ be the corrected speed and uncertainty from GPR at prediction cycle $t$, and $\hat V_{\text{ref}}$, $\tilde\sigma_{\text{ref}}$ the values stored at the last replanning event. For
each cell $c$ in the active route corridor $\mathcal{R}$ we form the change and
its uncertainty,
\begin{equation}
    \Delta V(c) = \big|\hat V_t(c) - \hat V_{\text{ref}}(c)\big|,
    \quad
    \sigma_{\Delta}(c) = \sqrt{\tilde\sigma_t^2(c) + \tilde\sigma_{\text{ref}}^2(c)},
    \label{eq:delta}
\end{equation}
and flag the cell when all three conditions hold:
\begin{align}
    \Delta V(c) &> \kappa\,\sigma_{\Delta}(c) && \text{(significant)}\label{eq:cond_sig}\\
    \Delta V(c) &> \delta                     && \text{(meaningful)}\label{eq:cond_mean}\\
    \tilde\sigma_t(c) &< \sigma_{\text{trust}} && \text{(reliable)}\label{eq:cond_rel}
\end{align}
 where $\kappa$ is the number of standard deviations by which the change must exceed the combined uncertainty, and $\delta$ is the minimum speed change threshold. Eq.~(\ref{eq:cond_sig}) requires the change to be large relative to what the model itself considers uncertain. Eq.~(\ref{eq:cond_mean}) discards changes too small to alter vehicle behaviour, and Eq.~(\ref{eq:cond_rel}) restricts the decision to cells the model can speak to at all, excluding the unsupported terrain on which $\hat V$ has reverted to the prior by construction.

Replanning is triggered when the flagged fraction of $\mathcal{R}$ exceeds $\rho$ on $P$ consecutive cycles, after which $\hat V_{\text{ref}}$ and $\tilde\sigma_{\text{ref}}$ are refreshed; otherwise the system continues monitoring. We set $\kappa = 3$ (three-sigma), $\delta = \SI{0.3}{\meter\per\second}$ (about $0.1\,V_{\max}$), $\sigma_{\text{trust}} = \SI{0.2}{\meter\per\second}$ (well below $\sigma_f$), $\rho = 0.02$, and $P = 2$ to reject single-cycle spikes.
\subsection{Why Gaussian Process Regression?}
\label{sec:why_gp}

The requirements of Sec.~\ref{sec:gp_setup} narrow the choice of estimator. The model must support online updates from a small number of observations and adapt without retraining model parameters. These requirements make GPR a natural choice for our setting. Unlike a neural regressor, which typically requires parameter optimization to incorporate newly collected data, GPR updates its posterior directly from the observations while retaining the existing prior.

The small-data setting is also well matched to GPR. During a traversal, the number of available speed observations is typically limited to hundreds or a few thousand, for which GPR can be trained and queried directly without the large datasets generally required by neural regressors. More importantly, the posterior provides both a speed estimate and an associated uncertainty. This uncertainty is used by the replanning gate in Sec.~\ref{sec:replan} to determine whether an online prediction is sufficiently supported to influence planning.

GPR also provides a natural fallback in regions where observations are insufficient. As the query terrain becomes less supported by the observations, the posterior prediction reverts toward the prior mean rather than freely extrapolating beyond the observed data. In our setting, the prior mean is the offline speed map, so the online model applies corrections where observations provide evidence while retaining the offline estimate elsewhere. This behavior is desirable for online adaptation because sparse or poorly supported observations cannot arbitrarily replace the prior.

The standard exact GP has $\mathcal{O}(N^3)$ computational complexity due to the kernel matrix solve. At the scale of a single traversal, however, where $N$ remains relatively small, this cost is practical for online adaptation.

\section{Evaluation \& Ablation}
\subsection{Offline Evaluation}
\label{sec:offline_eval}

We first evaluate the learned terrain-to-speed mapping offline using
teleoperated traversals from two sites, an off-road course and a runway with
adjacent unstructured terrain. Vehicle speeds are obtained from synchronized
GNSS position and Doppler velocity and accumulated over traversed map cells.
The recorded speeds serve as ground truth, and performance is measured using
RMSE. Since the traversals are teleoperated, the measurements reflect operator
judgment of terrain-dependent speed.

We use leave-one-bag-out cross-validation, holding out one drive for testing and fitting on the remaining drives. Feature standardization and GP hyperparameters are fit by marginal likelihood maximization on the training set. Traversed-area overlap between drives is below 2\%, limiting evaluation to previously unvisited
terrain. We compare three methods on each held-out trajectory: the offline
prior alone, GP (direct) with $m\equiv\bar v$ for absolute-speed prediction,
and \emph{GP\,+\,prior} with $m=V_{\text{prior}}$ for residual prediction.

\begin{table}[t]
\centering
\small
\setlength{\tabcolsep}{5pt}
\renewcommand{\arraystretch}{1.25}
\caption{Offline speed prediction (m/s), mean$\pm\text{std}$ over nested leave-one-bag-out folds ($N{=}7$ off-road, $N{=}4$ Runway). Best per column in bold.}
    \begin{tabular}{@{}c l ccc@{}}
    \toprule
     & Variant & RMSE\,$\downarrow$ & MAE\,$\downarrow$ & NLL\,$\downarrow$ \\
    \midrule
    \multirow{3}{*}{\rotatebox[origin=c]{90}{Off-road}}
      & Prior  & $0.84\pm0.14$          & $0.75\pm0.12$          & --               \\
      & GP (direct)  & $0.69\pm0.21$          & $0.55\pm0.17$          & $1.37\pm0.17$ \\
      & GP\,+\,prior & $\mathbf{0.67\pm0.11}$ & $\mathbf{0.54\pm0.06}$ & $\mathbf{1.27\pm0.19}$ \\
    \midrule
    \multirow{3}{*}{\rotatebox[origin=c]{90}{Runway}}
      & Prior   & $1.23\pm0.11$          & $1.13\pm0.12$          & --               \\
      & GP (direct)  & $0.59\pm0.15$          & $0.40\pm0.09$          & $1.68\pm0.20$ \\
      & GP\,+\,prior & $\mathbf{0.57\pm0.13}$ & $\mathbf{0.36\pm0.06}$ & $\mathbf{1.29\pm0.13}$ \\
    \bottomrule
    \end{tabular}
\label{tab:offline_eval}
\vspace{-0.4 cm}
\end{table}

Figure~\ref{fig:gp_costmaps} illustrates the costmaps of each arm with Table~\ref{tab:offline_eval} reporting the per arm Root Mean Square Error (\emph{RMSE}), Mean Absolute Error (\emph{MAE}) and the Negative Log-Likelihood (\emph{NLL}). Both GP arms improve on the
prior at both sites. \emph{GP\,+\,prior} is best on every metric, reducing RMSE by $20\%$
off-road and $54\%$ on the runway, with MAE reductions of $28\%$ and $68\%$.

The two arms separate less in point accuracy than in the quality of their
uncertainty. The RMSE and MAE gap between \emph{GP (direct)} and \emph{GP\,+\,prior} is small
at both sites and falls within the fold-to-fold spread, so the offline prior
buys little in average error once enough terrain has been observed. The NLL gap
is larger and site-dependent. \emph{GP\,+\,prior} reports nearly the same NLL at both
sites, $1.27$ off-road and $1.29$ on the runway, while \emph{GP (direct)} degrades from
$1.37$ to $1.68$. Its fold-to-fold consistency is also higher, with roughly half the
RMSE standard deviation of \emph{GP (direct)} off-road.

The variation in the sites explains this. On the runway terrain variation is limited, so a few drives span most of the feature space and \emph{GP (direct)} recovers speed
accurately. Off-road the terrain is far more heterogeneous, and the same number of drives leaves a substantial fraction of the map without nearby support in feature space (Fig.~\ref{fig:gp_costmaps}). Cells in that region fall back to the
mean function. Under \emph{GP (direct)} this is a single nominal speed applied
irrespective of terrain, which yields a confident prediction the data does not
support and inflates NLL. Under \emph{GP\,+\,prior} the fallback is
$V_{\text{prior}}$, which remains terrain-dependent. Predictive quality is
therefore governed less by how far the vehicle drives than by how diverse the
terrain is, and the offline prior earns its place in what the model reports
where it has not driven rather than in what it predicts where it has.
\begin{figure}
    \centering
    \includegraphics[width=0.9\linewidth]{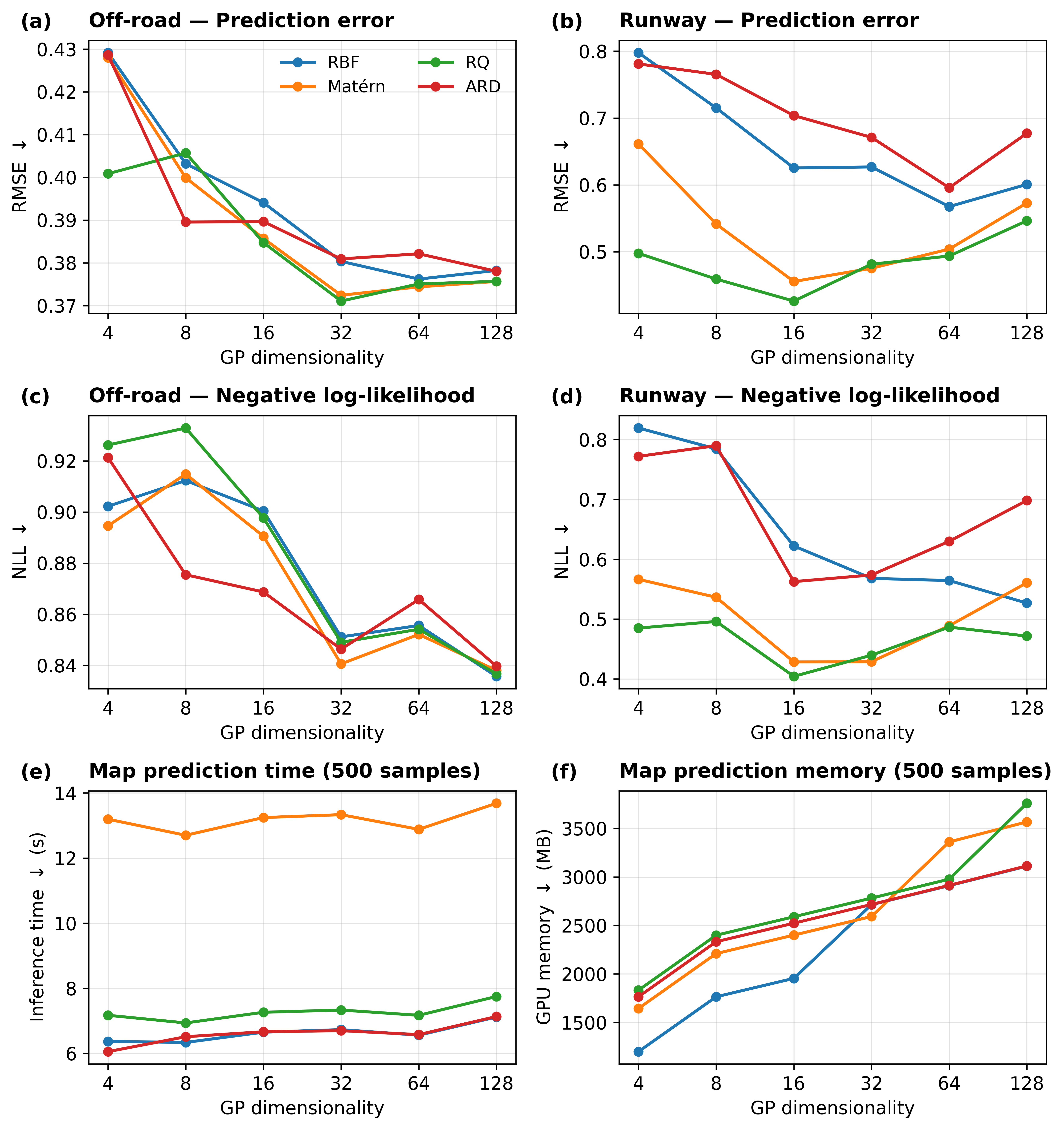}
    \caption{Kernel and dimensionality ablation. RMSE (a,b) and NLL (c,d) against retained PCA dimension per modality at the off-road and runway sites, for RBF, Mat\'ern, RQ, and ARD kernels. Map prediction time (e) and peak GPU memory (f) are measured at off-road with 500 samples. RQ at $D=32$ is retained.}
    \label{fig:kernel_ablation}
    \vspace{-0.4 cm}
\end{figure}
\subsection{Ablation Study}
\label{sec:ablation}

The kernel determines how observations propagate between terrain representations, so we ablate it against the PCA dimension retained per modality. A kernel with per-dimension lengthscales gains flexibility as $D$ grows, while an isotropic kernel does not, and both prediction time and GPU memory scale (we use GPyTorch~\cite{gardner2018gpytorch} for GPU accelerated GP computations) with $D$.

Four kernels are compared, chosen to span the modeling assumptions that plausibly apply to terrain-velocity residuals. Radial Basis Function (RBF) assumes a single isotropic length scale and infinite smoothness. Matérn relaxes smoothness to finite differentiability, accommodating sharp transitions between terrain classes. Rational Quadratic (RQ) mixes over length scales, representing coarse terrain regions and fine local roughness jointly. Automatic Relevance Determination (ARD) assigns a length scale per latent dimension, testing whether velocity-relevant signals concentrate in a few PCA directions.

Each configuration is fit on four training trajectories and scored on a held-out test set with under 1\% traversed-area overlap. Fig.~\ref{fig:kernel_ablation} shows RMSE and NLL against PCA dimension at both sites, together with map prediction time and peak GPU memory measured at off-road
with 500 samples.

Off-road, RMSE decreases with GP dimensionality for all kernels and saturates
beyond $D=32$ (Fig.~\ref{fig:kernel_ablation}a). RQ attains the lowest error
there at $0.371$. At the runway site the trend is non-monotonic. Every kernel
improves to a minimum near $D=16$ and degrades thereafter, and RQ is best at
$0.426$. RQ is the strongest or joint-strongest kernel at both sites and at
almost every dimensionality, so we adopt it throughout. The NLL trends follow
the same shape. Off-road, all kernels converge to approximately $0.84$ at
$D=128$. At runway, RQ is again lowest at $D=16$ with $0.404$, and NLL rises
for every kernel beyond that point. Map inference completes in approximately
$7$\,s for RBF, ARD and RQ at all dimensionalities. Mat\'ern incurs roughly
twice the computation time at approximately $13$\,s, which we attribute to the kernel
evaluation path in our GP implementation rather than to asymptotic complexity.
GPU memory grows monotonically but sublinearly in $D$, approximately linearly
in $\log_2 D$. The two sites do not share an optimum, and neither transfers
without cost.
We adopt $D=32$, which is $D_1=D_2=16$ components per modality, since off-road error has saturated there, the retained subspace holds over $70\%$ of the DINO and over $95\%$ of the LiDAR feature variance, and the added inference cost over RBF is negligible. The runway penalty reflects a smaller effective terrain diversity at that site rather than a failure of the representation, since both sites agree on the kernel and differ only in where the dimensionality optimum falls.

\section{Experiments}
\begin{figure}
    \centering
    \includegraphics[width=0.9\linewidth]{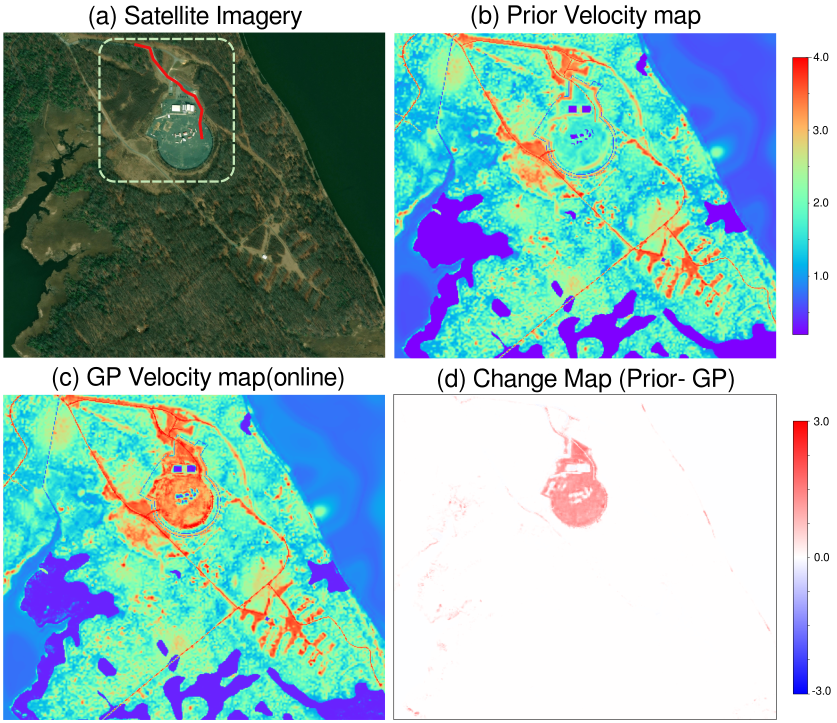}
    \caption{Online adaptation from simulation. (a) Overhead view of the site with the gravel region outlined and the autonomous trajectory overlaid. (b) Prior velocity map, which assigns low velocity to the gravel region. (c) GP map during the traversal in (a). (d) Difference between (c) and (b). Velocity increases across all gravel in the map, including regions distant from the trajectory, while buildings within the same region are unchanged.}
    \label{fig:sim}
    \vspace{-0.4 cm}
\end{figure}
\subsection{Simulation}
Initial experiments were performed in a Unity-based simulator of an outdoor, forested test facility that replicates the site's terrain and structures. The simulator runs a Clearpath Warthog ~\cite{clearpath_warthog} model and lets us isolate the behaviour of the adaptation mechanism under known conditions. The replanning parameters of Sec.~\ref{sec:replan} were set in this environment and held fixed for all field trials.
 
The gravel region marked in Fig.~\ref{fig:sim}a is assigned a high cost by the
prior map (Fig.~\ref{fig:sim}b). We attribute this to the region falling
outside the offline training distribution, as its overhead appearance resembles
that of standing water. The Warthog then drives autonomously across the gravel
along the trajectory shown in Fig.~\ref{fig:sim}a and acquires speed
observations. The updated GP costmap (Fig.~\ref{fig:sim}c) assigns a lower cost
to the entire gravel region, not only to the cells the vehicle traversed. The
difference from the prior is shown in Fig.~\ref{fig:sim}d.
 
The updates are grounded in terrain appearance rather than spatial proximity. All gravel regions in the map change cost, including those away from the driven trajectory. Buildings within the same region do not, despite being spatially adjacent to the observed cells. This is the behaviour the feature-space formulation is intended to produce, and it distinguishes the method from adaptation schemes that generalize by spatial correlation alone.

\subsection{Field Evaluation}
\label{sec:field_eval}
We deploy the system on a Clearpath Warthog at the two sites of Sec.~\ref{sec:offline_eval}. Global routes are computed on the speed map and supplied to the local stack as a tight corridor; local traversal uses TerrainNet~\cite{MengHLLWSLYCDOF23} for local traversability estimation coupled with MPPI~\cite{williams2017information}, which tracks the corridor while respecting local terrain. Trials are matched start/goal, one traverse per arm, under a \SI{4}{\meter\per\second} speed cap on the runway and \SI{3}{\meter\per\second} off-road. Four arms are compared: the static prior, the two offline-fit GP variants of Sec.~\ref{sec:offline_eval} applied as fixed maps, and the online system, which begins from the static prior and revises the corridor as observations accumulate.

Through these experiments we address the following questions:
\begin{enumerate}
    \item Does the framework correct the predicted speed and the resulting
    route when the prior is erroneous?
    \item Are these corrections attainable within a single traverse, or do
    they require an offline refit between missions?
    \item Does the adapted map match or improve distance, effective velocity,
    and jerk relative to the static costmap on matched start/goal trials?
    \item Does adaptation capture vegetation change arising from seasonal or
    temporal drift between the prior's acquisition and deployment?
\end{enumerate}

\subsubsection{\textbf{Correcting an Erroneous Prior}}
\begin{figure}
    \centering
    \includegraphics[width=0.95\linewidth]{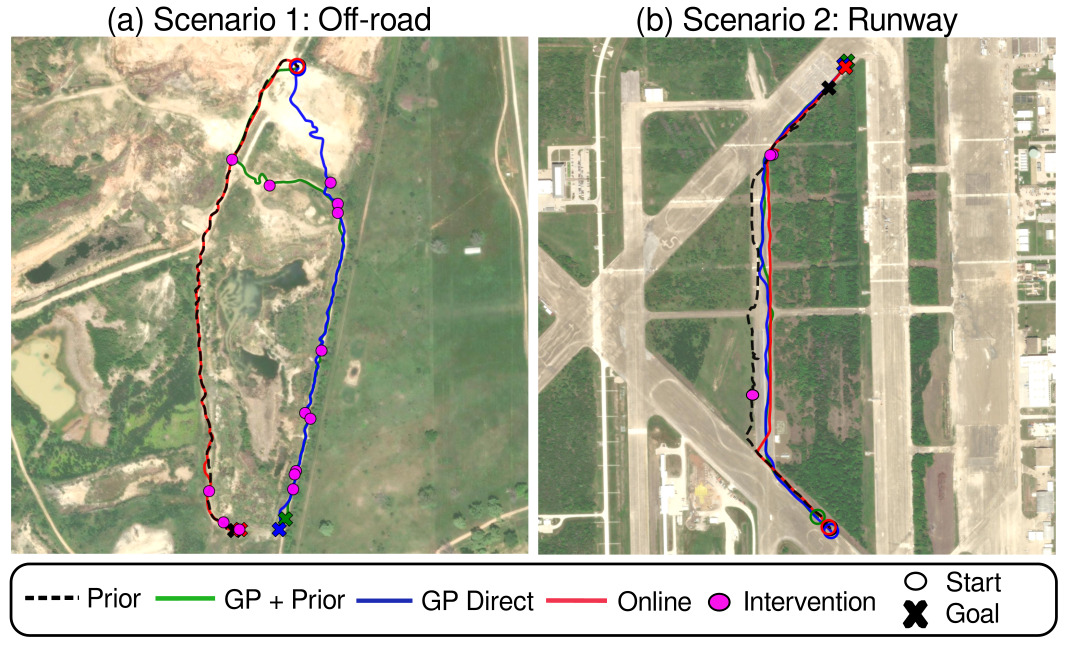}
    \caption{Executed trajectories at both field sites. (a) Off-road. (b) Runway.
    The static prior (black) routes through vegetation at both sites. Both GP arms
    recover the trail corridor off-road and the paved surface on the runway,
    although their executed tracks differ locally. The Online arm (red) starts from
    the prior and revises its corridor during the traverse, which is visible on the
    runway. Magenta markers denote operator interventions. Goal markers do not coincide because runs terminate on a waypoint acceptance radius.}
    \label{fig:field_traj}
    \vspace{-0.4 cm}
\end{figure}

At both sites the static prior routes the vehicle through vegetation.
Off-road, the weight it places on the Open Street Map (OSM) trail feature does not overcome the
shorter distance through dense vegetation (Fig.~\ref{fig:field_traj}a). On the
runway it under-values the paved surface and follows the western perimeter
(Fig.~\ref{fig:field_traj}b). In both cases the error is one of relative cost
between two traversable corridors, which appearance and OSM features do not
resolve.
 
Speed observations resolve it. Pavement and trail differ sharply from
vegetation in achievable speed even where they differ little in prior cost.
Both GP arms correct the map accordingly, routing across the runway at one site
and along the trail at the other. GP (direct) recovers the same corridors
without any prior, which confirms that the change is driven by the speed signal rather than by reweighting the prior.
 
The arms separate in execution rather than corridor choice. Both recover the
same off-road trail corridor, though their executed tracks differ locally.
GP\,+\,prior completes with one intervention against nine for GP (direct).
Under GP (direct), cells outside the observed feature support revert to nominal speed.
Under GP\,+\,prior the same cells retain the prior's estimate. The two arms share observations, the corridor and differ only in the mean function, which we take as the cause of the gap in interventions.

\subsubsection{\textbf{Online Adaptation During a Traverse}}
The Online arm begins from the static prior and revises the corridor as observations accumulate, which tests whether the corrections are attainable within a single traverse.

On the runway it succeeds, initially following the prior's perimeter route. It accumulates observations that contradict the prior's valuation of the adjacent paved surface and reroutes mid-traverse onto the runway. Elapsed time falls from \SI{697}{\second} to \SI{468}{\second} and path length from \SI{1346}{\meter} to \SI{1227}{\meter}.

Off-road it does not, for two compounding reasons. First, the correction requires contact, since the prior's undervaluation of the trail can only be revised once the vehicle has driven the vegetation, so no correction is available before commitment. Second, by the time one was available, rerouting was no longer geometrically attractive. The trail lies on the far side of the quarry, and switching would have required backtracking around it at greater distance than completing the vegetation route. The adaptation itself succeeded, and the final online costmap in Fig.~\ref{fig:gp_costmaps} recovers a trail route, but it was reached too late to be worth adopting.

The distinction is when evidence becomes actionable. On the runway the mis-valued terrain lies alongside the executed route, so the correction arrives while an alternative is still cheap to adopt. Off-road it arrives only after commitment, and site geometry makes late switching costlier than the error it corrects.
\begin{table}[t]
  \centering
  \setlength{\tabcolsep}{4pt}
  \begin{tabular}{@{}c l r r r r r c@{}}
    \toprule
    & Variant & $T_{\text{goal}}$ & $D$ & $\bar{v}$ & $j_{\text{rms}}$ & $\sigma_{a_z}$  & $I$ \\
    & & [\si{\second}] & [\si{\meter}] & [\si{\meter\per\second}] & [\si{\meter\per\second\cubed}] & [\si{\meter\per\second\squared}] & \\
    \midrule
    \multirow{4}{*}{\rotatebox[origin=c]{90}{Off-road}}
      & Prior          & 539 & 705 & 1.30 & 27.89& 1.09  & 2 \\
      & GP\,+\,prior   & 538 & 766 & \textbf{1.42} & \textbf{21.74} & \textbf{0.83} & \textbf{1} \\
      & GP (direct)    & 773 & 776 & 1.00 & 29.20 & 1.15  & 9\\
      & Online         & 572 & 717 & 1.25 & 26.26 & 1.05  & 2 \\
    \midrule
    \multirow{4}{*}{\rotatebox[origin=c]{90}{Runway}}
      & Prior          & 697 & 1346 & 1.93 & 36.46 & 1.66  & 2\\
      & GP\,+\,prior   & 430 & 1227 & \textbf{2.85} & \textbf{23.30} & \textbf{1.05} & \textbf{0}\\
      & GP (direct)    & 453 & 1263 & 2.78 & 27.06 & 1.16 & \textbf{0}\\
      & Online         & 468 & 1226 & 2.61 & 28.60 & 1.17 & 1\\
    \bottomrule
  \end{tabular}
  \caption{Field results on matched start/goal traverses, one traverse per arm. $T_{\text{goal}}$ is elapsed time from first to last motion including stops and interventions; $D$ is path length; $\bar{v} = D/T_{\text{goal}}$ is the effective average velocity; $j_{\text{rms}}$ and $\sigma_{a_z}$ are RMS jerk and RMS vertical acceleration over autonomous moving samples; $I$ counts human interventions. Runway trials ran under a \SI{4}{\meter\per\second} speed cap against \SI{3}{\meter\per\second} off-road, so $j_{\text{rms}}$ and $\sigma_{a_z}$ are not commensurable across sites; only within-site comparisons are meaningful.}
  \label{tab:field}
  \vspace{-0.6 cm}
\end{table}
\subsubsection{\textbf{Traversal Metrics}}
Table~\ref{tab:field} summarizes the traversal metrics. GP\,+\,prior improves effective velocity over the static prior at both sites, from 1.30 to \SI{1.42}{\meter\per\second} off-road and from 1.93 to
\SI{2.85}{\meter\per\second} on the runway. RMS jerk decreases by 22\% and 36\%, while vertical acceleration decreases by 24\% and 37\%, respectively. Thus, the corrected map improves both traversal speed and ride quality, while also reducing operator interventions.

Distance changes with the selected route. On the runway, the corrected route is both shorter and faster, reducing path length from \SI{1346}{\meter} to \SI{1227}{\meter}. Off-road, the corrected route is longer (\SI{766}{\meter} versus \SI{705}{\meter}) because it replaces the shorter vegetation route with the trail, while maintaining nearly identical elapsed time and reducing jerk and interventions.

The Online arm improves on the static prior across all runway metrics. Since GP\,+\,prior requires prior teleoperated data from the same site, it serves as a reference rather than a deployment baseline for a new site. Without such site-specific training, Online recovers 74\% of the runway velocity gain of GP\,+\,prior within a single traverse. Its RMS jerk is higher (28.60 versus 23.30), consistent with the mid-traverse reroute introducing a velocity discontinuity that a pre-computed route avoids, while elapsed time is still reduced by 33\%. Off-road, the correction arrives too late to produce a beneficial reroute, so the Online metrics remain close to the static prior.

GP (direct) is the only arm that degrades relative to the prior off-road, falling to \SI{1.00}{\meter\per\second} with nine interventions, while remaining competitive on the runway. This reflects the execution failure discussed above, where unsupported regions revert to the nominal mean rather than the terrain-dependent prior.

\subsubsection{\textbf{Seasonal and Temporal Drift}}
\begin{figure}[t]
    \centering
    \includegraphics[width=0.95\linewidth]{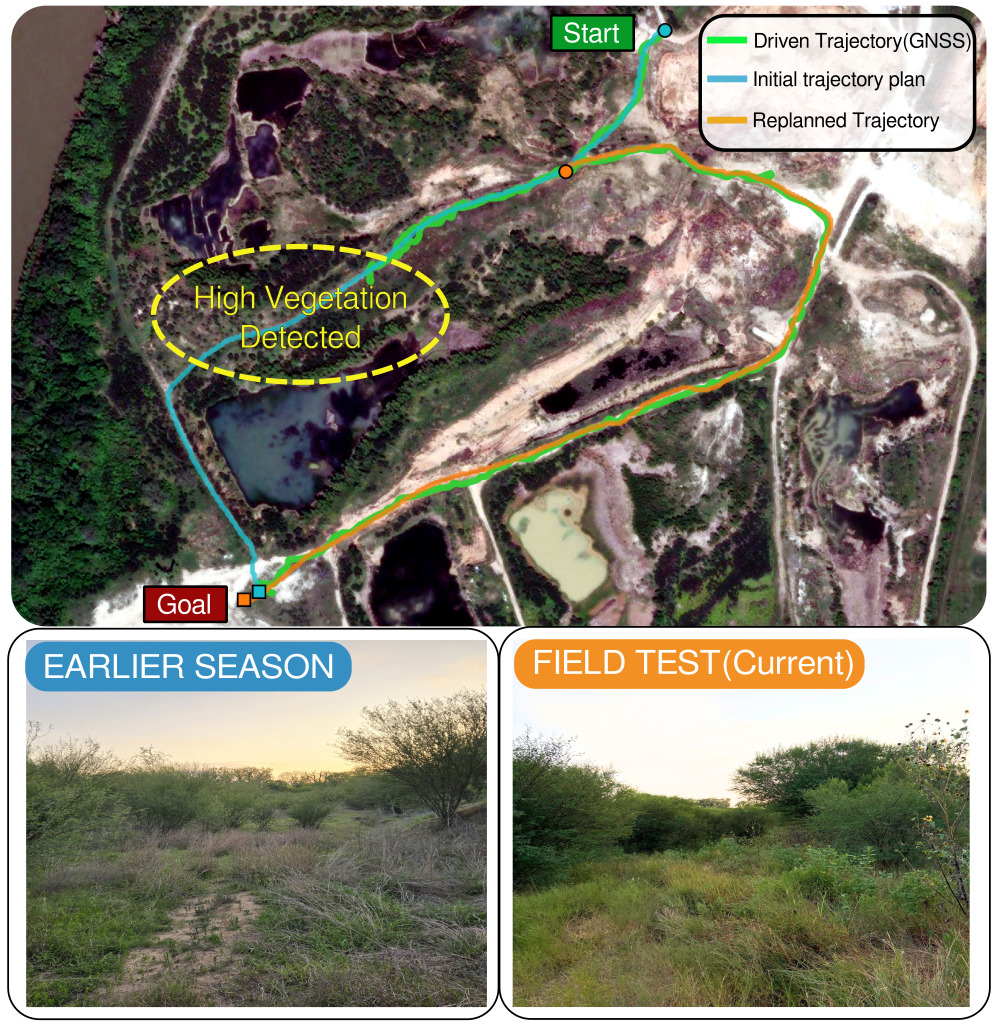}
    \caption{Recovery from a stale prior under vegetation growth. Top, the initial
    plan (blue) routes through a region that was traversable in the earlier-season
    data used to build the prior. The vehicle enters the region, records reduced
    speeds, and the local planner halts. The global planner replans under the
    updated map and the vehicle follows the detour (orange) to the goal. The driven
    trajectory is shown in green. Bottom, ground-level views of the same stretch in
    the earlier season (left) and at the time of the field test (right).}
    \label{fig:season}
    \vspace{-0.4 cm}
\end{figure}

The prior map for this site was generated from earlier-season overhead data, when the region marked in Fig.~\ref{fig:season} was traversable. By the time of the field test, vegetation growth had rendered the same region impassable (Fig.~\ref{fig:season}, bottom), causing the global planner to initially route the vehicle through it under the stale prior.

As the vehicle entered the overgrown region, the observed speed decreased. These observations were incorporated by the GP, which increased the predicted cost of the affected cells. The local planner subsequently failed to find a feasible path through the vegetation and halted, triggering global replanning. With the updated costmap, the global planner selected a detour along the trails to the east, which the vehicle followed to the goal (Fig.~\ref{fig:season}, top).

This trial demonstrates that the proposed pipeline can adapt to a stale prior during deployment and recover a feasible route from newly observed terrain conditions. It does not, however, establish seasonal robustness in general. The experiment covers a single site, traversal, and type of seasonal change. Vegetation growth also produces an appearance shift within the conditions seen by the feature encoder, whereas changes such as snow cover may introduce a substantially larger input-distribution shift; such cases are outside the scope of this evaluation.

\section{Discussion \& Conclusion}
We presented a pipeline that predicts vehicle speed from fused overhead appearance and geometry embeddings, using vehicle speed observations for online adaptation. An offline prior enters through the GP mean, allowing the same formulation to operate with or without a prior. Field trials at two sites show that the method can correct a stale prior, improving effective velocity and reducing operator interventions. The different outcomes at the runway and the off-road site indicate that adaptation helps most when evidence arrives while an alternative route is still affordable. The corrections follow terrain identity rather than spatial proximity, as demonstrated in simulation by propagation across gravel while leaving embedded buildings unchanged.

The method has two main limitations. First, discrete obstacles such as buildings, trees, and fences cannot be recovered from speed observations alone, because inaccessible cells provide no supervision. Integrating local obstacle detections into the global map is a natural extension. Second, speed supervision depends on the driving policy. Under teleoperation, speed reflects terrain response directly. Under autonomy, it also reflects the local planner, so changes in planner behavior or platform may be attributed to terrain.

\bibliographystyle{IEEEtran}
\bibliography{IEEEabrv,reference}

\begin{thebibliography}{10}
\providecommand{\url}[1]{#1}
\csname url@samestyle\endcsname
\providecommand{\newblock}{\relax}
\providecommand{\bibinfo}[2]{#2}
\providecommand{\BIBentrySTDinterwordspacing}{\spaceskip=0pt\relax}
\providecommand{\BIBentryALTinterwordstretchfactor}{4}
\providecommand{\BIBentryALTinterwordspacing}{\spaceskip=\fontdimen2\font plus
\BIBentryALTinterwordstretchfactor\fontdimen3\font minus \fontdimen4\font\relax}
\providecommand{\BIBforeignlanguage}[2]{{%
\expandafter\ifx\csname l@#1\endcsname\relax
\typeout{** WARNING: IEEEtran.bst: No hyphenation pattern has been}%
\typeout{** loaded for the language `#1'. Using the pattern for}%
\typeout{** the default language instead.}%
\else
\language=\csname l@#1\endcsname
\fi
#2}}
\providecommand{\BIBdecl}{\relax}
\BIBdecl

\bibitem{silver2008high}
D.~Silver, J.~A. Bagnell, and A.~Stentz, ``High performance outdoor navigation from overhead data using imitation learning,'' in \emph{Robotics: Science and Systems}, 2008.

\bibitem{viswanath2026learningtraversabilitylonghorizon}
\BIBentryALTinterwordspacing
K.~Viswanath, J.~M. Gregory, S.~Kolhe, and S.~Saripalli, ``Learning traversability for long horizon off-road navigation,'' 2026. [Online]. Available: \url{https://arxiv.org/abs/2607.23743}
\BIBentrySTDinterwordspacing

\bibitem{gasparino2022wayfast}
M.~V. Gasparino, A.~N. Sivakumar, Y.~Liu, A.~E.~B. Velasquez, V.~A.~H. Higuti, J.~Rogers, H.~Tran, and G.~Chowdhary, ``{WayFAST}: Navigation with predictive traversability in the field,'' \emph{IEEE Robotics and Automation Letters}, vol.~7, no.~4, pp. 10\,651--10\,658, 2022.

\bibitem{cai2024evora}
X.~Cai, S.~Ancha, L.~Sharma, P.~R. Osteen, B.~Bucher, S.~Phillips, J.~Wang, M.~Everett, N.~Roy, and J.~P. How, ``{EVORA}: Deep evidential traversability learning for risk-aware off-road autonomy,'' \emph{IEEE Transactions on Robotics}, vol.~40, pp. 3756--3777, 2024.

\bibitem{cai2022risk}
X.~Cai, M.~Everett, J.~Fink, and J.~P. How, ``Risk-aware off-road navigation via a learned speed distribution map,'' in \emph{IEEE/RSJ International Conference on Intelligent Robots and Systems (IROS)}, 2022, pp. 2931--2937.

\bibitem{sivaprakasam2026distillingglobaltraversabilitypriors}
\BIBentryALTinterwordspacing
M.~Sivaprakasam, S.~Triest, M.~Nye, D.~Atha, S.~Khattak, D.~Fan, W.~Wang, and S.~Scherer, ``Distilling global traversability priors for image-based affordance prediction in off-road environments,'' 2026. [Online]. Available: \url{https://arxiv.org/abs/2607.17984}
\BIBentrySTDinterwordspacing

\bibitem{castro2023how}
M.~G. Castro, S.~Triest, W.~Wang, J.~M. Gregory, F.~Sanchez, J.~G. Rogers, and S.~Scherer, ``How does it feel? self-supervised costmap learning for off-road vehicle traversability,'' in \emph{IEEE International Conference on Robotics and Automation (ICRA)}, 2023, pp. 931--938.

\bibitem{frey2023fast}
J.~Frey, M.~Mattamala, N.~Chebrolu, C.~Cadena, M.~Fallon, and M.~Hutter, ``Fast traversability estimation for wild visual navigation,'' in \emph{Robotics: Science and Systems}, 2023.

\bibitem{sivaprakasam2025salon}
M.~Sivaprakasam, S.~Triest, C.~Ho, S.~Aich, J.~Lew, I.~Adu, W.~Wang, and S.~Scherer, ``{SALON}: Self-supervised adaptive learning for off-road navigation,'' 2024.

\bibitem{sofman2006improving}
B.~Sofman, E.~Lin, J.~A. Bagnell, N.~Vandapel, and A.~Stentz, ``Improving robot navigation through self-supervised online learning,'' in \emph{Proceedings of Robotics: Science and Systems}, Philadelphia, Pennsylvania, USA, 2006.

\bibitem{wei2020energy}
M.~Wei and V.~Isler, ``Energy-efficient path planning for ground robots by combining air and ground measurements,'' in \emph{Proceedings of The 2nd Annual Conference on Robot Learning}, J.~Kober, V.~Isler, and J.~P. Taylor, Eds., vol. 100.\hskip 1em plus 0.5em minus 0.4em\relax PMLR, 2020, pp. 1099--1108.

\bibitem{quann2020offroad}
M.~Quann, L.~Ojeda, W.~Smith, D.~Rizzo, M.~Castanier, and K.~Barton, ``Off-road ground robot path energy cost prediction through probabilistic spatial mapping,'' \emph{Journal of Field Robotics}, vol.~37, no.~3, pp. 421--439, 2020.

\bibitem{cunningham2017locally}
C.~Cunningham, M.~Ono, I.~Nesnas, J.~Yen, and W.~L. Whittaker, ``Locally-adaptive slip prediction for planetary rovers using {G}aussian processes,'' in \emph{IEEE International Conference on Robotics and Automation (ICRA)}, 2017, pp. 5487--5494.

\bibitem{10.7551/mitpress/3206.001.0001}
\BIBentryALTinterwordspacing
C.~E. Rasmussen and C.~K.~I. Williams, \emph{Gaussian Processes for Machine Learning}.\hskip 1em plus 0.5em minus 0.4em\relax The MIT Press, 11 2005. [Online]. Available: \url{https://doi.org/10.7551/mitpress/3206.001.0001}
\BIBentrySTDinterwordspacing

\bibitem{simeoni2025dinov3}
\BIBentryALTinterwordspacing
O.~Sim{\'eoni}, H.~V. Vo, M.~Seitzer, F.~Baldassarre, M.~Oquab, C.~Jose, V.~Khalidov, M.~Szafraniec, S.~E. Yi, M.~Ramamonjisoa, F.~Massa, D.~Haziza, L.~Wehrstedt, J.~Wang, T.~Darcet, T.~Moutakanni, L.~Sentana, C.~Roberts, A.~Vedaldi, J.~Tolan, J.~Brandt, C.~Couprie, J.~Mairal, H.~J{\'e}gou, P.~Labatut, and P.~Bojanowski, ``Dinov3,'' \emph{CoRR}, vol. abs/2508.10104, August 2025. [Online]. Available: \url{https://doi.org/10.48550/arXiv.2508.10104}
\BIBentrySTDinterwordspacing

\bibitem{usgs_lidar_2024}
\BIBentryALTinterwordspacing
{U.S. Geological Survey}, ``3d elevation program ({3DEP}) - {Lidar} {Point} {Cloud},'' U.S. Geological Survey, 2024, accessed: 2026. [Online]. Available: \url{https://apps.nationalmap.gov/lidar-explorer/}
\BIBentrySTDinterwordspacing

\bibitem{Jolliffe2002Principal}
I.~T. Jolliffe, \emph{Principal Component Analysis}, 2nd~ed., ser. Springer Series in Statistics.\hskip 1em plus 0.5em minus 0.4em\relax New York: Springer-Verlag, 2002.

\bibitem{gardner2018gpytorch}
J.~R. Gardner, G.~Pleiss, D.~Bindel, K.~Q. Weinberger, and A.~G. Wilson, ``Gpytorch: Blackbox matrix-matrix gaussian process inference with gpu acceleration,'' in \emph{Advances in Neural Information Processing Systems}, 2018.

\bibitem{clearpath_warthog}
{Clearpath Robotics}, ``Warthog amphibious unmanned ground vehicle,'' \url{https://clearpathrobotics.com/warthog-unmanned-ground-vehicle-robot/}, 2016.

\bibitem{MengHLLWSLYCDOF23}
\BIBentryALTinterwordspacing
X.~Meng, N.~Hatch, A.~Lambert, A.~Li, N.~Wagener, M.~Schmittle, J.~Lee, W.~Yuan, Z.~Q. Chen, S.~Deng, G.~Okopal, D.~Fox, B.~Boots, and A.~Shaban, ``Terrainnet: Visual modeling of complex terrain for high-speed, off-road navigation.'' in \emph{Robotics: Science and Systems}, 2023. [Online]. Available: \url{http://dblp.uni-trier.de/db/conf/rss/rss2023.html}
\BIBentrySTDinterwordspacing

\bibitem{williams2017information}
\BIBentryALTinterwordspacing
G.~Williams, N.~Wagener, B.~Goldfain, P.~Drews, J.~M. Rehg, B.~Boots, and E.~A. Theodorou, ``Information theoretic mpc for model-based reinforcement learning,'' in \emph{2017 IEEE International Conference on Robotics and Automation (ICRA)}.\hskip 1em plus 0.5em minus 0.4em\relax IEEE, 2017, pp. 1714--1721. [Online]. Available: \url{https://ieee.org}
\BIBentrySTDinterwordspacing

\end{thebibliography}
\end{document}